\documentclass[letterpaper]{article} %
\usepackage{aaai2027}  %
\usepackage[hyphens]{url}  %
\usepackage{graphicx} %
\usepackage{natbib}  %
\usepackage{caption} %
\usepackage{algorithm}
\usepackage{algorithmic}
\usepackage{amsmath}

\usepackage{newfloat}
\usepackage{listings}
\DeclareCaptionStyle{ruled}{labelfont=normalfont,labelsep=colon,strut=off} %
\floatstyle{ruled}
\newfloat{listing}{tb}{lst}{}
\floatname{listing}{Listing}

\usepackage{booktabs}
\usepackage{xspace}

\title{Adaptive Frame-Rate for Real-Time Streaming Vision-Language Models}
\author{
    Giorgio Cruciata\thanks{Corresponding author: \texttt{giorgio.cruciata@axelera.ai}}, Gennaro Gala, Thomas Verelst, Theodoros Rekatsinas\thanks{Now at University of Zurich (UZH).}
}
\affiliations{
    Axelera AI\\

}

\newcommand{\controltoken}[1]{\ifmmode\text{\texttt{#1}}\else\texttt{#1}\fi\xspace}
\newcommand{\sensehi}{\controltoken{<|hi-fps|>}}
\newcommand{\senselo}{\controltoken{<|lo-fps|>}}
\newcommand{\tstart}{\controltoken{<|res|>}}
\newcommand{\tsilence}{\controltoken{<|sil|>}}

\usepackage{xcolor}
\usepackage{tabularx}

\definecolor{sensecolor}{HTML}{1F5FA6}   %
\definecolor{disccolor}{HTML}{A04A00}    %
\definecolor{viscolor}{HTML}{595959}     %
\newcommand{\ctok}[2]{{\color{#1}\detokenize{#2}}}

\newcommand{\promptpanel}[3]{%
\begin{minipage}[t!]{\columnwidth}
\centering
\textbf{#1}\par
\vspace{2pt}
\begingroup
\setlength{\fboxsep}{5pt}
\fbox{%
\parbox[t][#2][t]{\dimexpr\linewidth-2\fboxsep-2\fboxrule\relax}{%
\raggedright
\ttfamily\fontsize{6.3pt}{7.1pt}\selectfont
#3
}}%
\endgroup
\end{minipage}%
}

\begin{document}

\maketitle

\begin{abstract}
Deployment of streaming vision-language models (VLMs), especially on edge devices, is constrained by strict memory, power, and latency budgets. Processing videos at a fixed frame rate is computationally inefficient, particularly for videos with long static periods and brief task-relevant events. Prior work has shown that the optimal frame rate is highly task-dependent: denser sampling can capture fine-grained motion but may also introduce redundant visual context, reducing accuracy on static-content tasks.
In this paper, we present a training framework that teaches streaming VLMs two coupled online controls: \emph{sensing}, which selects the frame rate for the next second of video, and \emph{discourse}, which decides whether to generate a response at any given frame.
We implement these controls through dedicated sensing and discourse control tokens, allowing the model to adapt its visual sampling rate and determine when to answer.
To train these controls, we convert temporally grounded video annotations into multi-turn streaming conversations with frame-level control labels.
Fine-tuning Qwen3 and Qwen3.5 models on this data yields StreamODA (Observe, Decide, Attend). On OVO-Bench and StreamingBench, StreamODA matches the accuracy of a fixed-frame-rate streaming model while processing far fewer input tokens, and its learned sensing policy is substantially more accurate than a random policy that uses the high rate equally often.
\end{abstract}

\section{Introduction}
\begin{figure*}[t]
    \centering
    \includegraphics{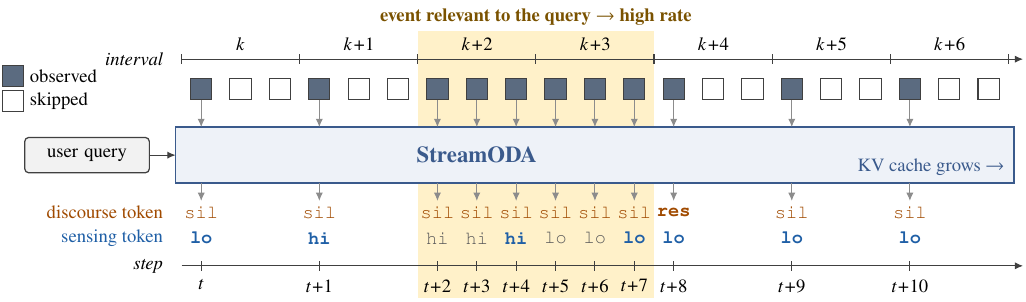}
    \caption{\textbf{Streaming decision process of StreamODA.} Time is split into one-second intervals ($k$), each with three frame slots, at $k.0$, $k.3$, and $k.7$\,s. Each observed frame is one step of the model ($t$), at which it emits a sensing token and a discourse token (\texttt{sil}, \texttt{res}, \texttt{lo}, and \texttt{hi} stand for \tsilence, \tstart, \senselo, and \sensehi). The sensing token at the last step of an interval (in bold) sets the rate of the next interval: \sensehi opens all three slots, \senselo only the one at $k.0$. Here, the model raises the rate before an expected event, observes it in silence, responds with \tstart, and returns to the low rate.}
    \label{fig:overview}
\end{figure*}
Modern vision-language models (VLMs) have achieved impressive performance on offline video understanding \citep{lin2024video, internvideo25}.
Streaming VLMs, however, face different challenges: they must reason online, within fixed latency, memory, and power budgets~\citep{lin2024video,internvideo,chen2024videollmonline,tong2026streamingllmsurvey}.
The simplest solution is to process the stream at a fixed frame rate. Dense sampling, however, is expensive, especially during long static periods, since it grows both the visual context and the KV cache.
Conversely, sampling too sparsely risks missing short but task-critical events.
This trade-off matters most for always-on edge applications such as inspection, robotics, driving, and wearable assistants, whose streams are often redundant, with only occasional short task-relevant changes \citep{gallego2020event, wang2026active, shi2020communication}.

Prior work has shown that a suitable frame rate depends on the task rather than following a universal ``more is better'' rule~\citep{zhiy2021mgsampler}.
Across streaming VLMs, increasing the frame rate helps motion-intensive tasks, but often provides little benefit, or even degrades performance, on tasks that rely primarily on static visual information~\citep{xia2025streamo,li2025f16}.
Choosing \emph{which} frames to keep can instead improve accuracy without increasing the number of frames. Adaptive Keyframe Sampling~\citep{tang2025aks} and query-aware frame selection~\citep{hu2025frameselection} show that selecting informative frames is often more valuable than uniformly increasing the frame rate.
Together, these results suggest that observation should adapt to the task and to the scene: more frames when relevant events are brief or change quickly, and fewer frames when additional ones are redundant.

While existing streaming systems primarily reduce cost through bounded memory, token selection, or adaptive computation after frames have been acquired~\citep{qian2024videostreaming, wu2024videollmmod}, we instead make the frame rate of future observations an explicit action of the model.
Our streaming VLMs learn two online controls: \emph{sensing}, which selects the frame rate for the next second of the stream, and \emph{discourse}, which decides whether to generate a response at the currently observed frame.
These controls are inherently coupled: every observed frame provides both new visual evidence and an opportunity to emit a response. The sensing policy therefore determines not only how much visual information the model receives, but also how often the model can decide to respond.
We focus on real-time perception and forward responding, and not on questions about content that has already passed.

We implement these controls with four special tokens added to the vocabulary. The sensing tokens, \sensehi and \senselo, select the frame rate for the next one-second interval, while the discourse tokens, \tstart and \tsilence, decide whether to begin a response or remain silent at the current frame.
For training, we convert temporally grounded video annotations into multi-turn streaming conversations with frame-level labels for sensing and discourse. During training, the data loader retrieves only the frames selected by each conversation's sensing labels, so the model sees the visual evidence available under those decisions. We train \textbf{StreamODA} (Observe, Decide, Attend) by supervised fine-tuning of Qwen3-VL-8B-Instruct~\citep{qwen3technicalreport}, and apply the same approach to Qwen3.5-4B and Qwen3.5-2B~\citep{qwen35}.
On OVO-Bench and StreamingBench, StreamODA is competitive with strong streaming models while using far fewer input tokens than a fixed-rate baseline. Experiments with oracle controls further show that better sensing and discourse policies could bring further gains.

Our contributions are:
\begin{enumerate}%

    \item We make the frame rate a learned model action: at every observed frame, StreamODA emits a sensing token that selects the frame rate of the \emph{next} one-second interval, jointly with a discourse token that decides whether the video observed so far warrants a response (Figure~\ref{fig:overview}). To our knowledge, prior streaming VLMs treat the frame rate as a fixed hyperparameter, and not as a model decision.

    \item We show that adaptive sensing controls more than the frame rate: every observed frame is also a decision point, so increasing the frame rate before an anticipated event also gives the model more chances to time its response. 

    \item We introduce a data pipeline (Section~\ref{sec:data-pipeline}) that converts temporally grounded annotations into streaming conversations with a sensing label and a discourse label at every step. The model is trained only on the frames that its sensing labels select, which avoids a mismatch between training on dense video and observing at an adaptive rate (Figure~\ref{fig:annotation-flow}).

    \item We demonstrate the framework by fine-tuning Qwen3-VL-8B-Instruct, Qwen3.5-4B, and Qwen3.5-2B, which yields StreamODA. StreamODA-8B achieves higher average accuracy than AURA on OVO-Bench and ranks second to AURA on StreamingBench (Tables~\ref{tab:ovobench} and~\ref{tab:streamingbench}). In a separate comparison on the same 20 OVO-Bench episodes, StreamODA-4B uses about 40\% fewer input tokens than AURA after 30 seconds of video (Figure~\ref{fig:matched-efficiency}).
\end{enumerate}

\section{Method}

We consider a streaming vision-language model that receives video frames over time, together with a user query that can arrive at any point in the stream.
The query can ask about an event in the past (a \emph{backward} task), about the current state of the scene (a \emph{real-time} task), or about an event that has not happened yet (a \emph{forward} task).
In all cases, the model can only use the frames it has observed so far, and after each new frame it decides whether to respond or to stay silent.
In this work, we focus on real-time and forward tasks. %

\paragraph{Streaming Decision Process.}
We process the stream one second at a time, and call each second an \emph{interval}, indexed by $k$. Each interval is observed at one of two rates. At the low rate, the model observes a single frame, at $k.0$\,s. At the high rate, it observes three frames, at $k.0$, $k.3$, and $k.7$\,s (that is, at $0$, $1/3$, and $2/3$ of the interval). The stream starts at the low rate.
We call each observed frame a \emph{step}, indexed by $t$, and let $x_t$ denote the frame observed at step $t$. At every step, the model emits a sensing action $s_t \in \mathcal{S}$ followed by a discourse action $d_t \in \mathcal{D}$, where
\[
\begin{aligned}
\mathcal{S} &= \{\senselo, \sensehi\},\\
\mathcal{D} &= \{\tsilence, \tstart\}.
\end{aligned}
\]
The discourse action $d_t$ is about the frames $x_{\le t}$ observed so far: with \tsilence, the model keeps watching and outputs no text; with \tstart, it starts a response based on these frames.
The sensing action is about the next interval. Let $t_k$ denote the last step of interval $k$, that is, the frame at $k.0$\,s at the low rate and the frame at $k.7$\,s at the high rate. Only $s_{t_k}$ is used: it selects the rate of interval $k{+}1$. Sensing actions at earlier steps of the same interval do not change which frames are observed, but we still train them (Section~\ref{sec:training}).
For example, \sensehi at $1.0$\,s in a low-rate interval opens the frames at $2.0$, $2.3$, and $2.7$\,s, and \senselo at $2.7$\,s returns the model to a single frame at $3.0$\,s. Figure~\ref{fig:overview} shows this process.

We use two separate actions because they answer different questions.
First, the right rate depends on what happens in the stream: intervals where nothing relevant to the query changes can be observed at the low rate, while intervals with relevant changes need the high rate.
Second, the right discourse action does not depend only on whether something changes. The model should stay silent while the frames observed so far are not enough to answer, and start a response once they are enough, or when new frames add new information relevant to the query.
The two actions are still linked: the model can only respond at a step, so the high rate also gives it more chances to respond, three per interval instead of one.

\subsection{Data Generation Pipeline}
\label{sec:data-pipeline}
We build our training data from existing video datasets with time annotations, and turn each sample into a streaming conversation with a sensing label and a discourse label at every step.
These datasets give text and time in two forms: (1) question answering (QA) samples give an \emph{evidence span}, the part of the video needed to answer, and the answer is due at the end of this span, and (2) narration samples (narration, action captioning, event captioning, and event grounding) give text descriptions with timestamps.
No dataset gives sensing labels. Building these labels is the main job of our data pipeline, and we do it differently for QA and narration samples, as described next.
To build the labels, we use the whole video, including frames that come after the current step; the model itself never sees these frames. %

\begin{figure}[t]
    \centering
\includegraphics{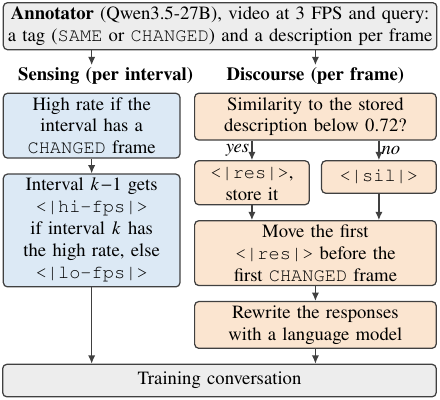}
\caption{\textbf{Labeling of narration samples.} The annotator tags and describes every frame. The tags give the sensing labels, one rate per interval (left). The descriptions give the discourse labels, one per frame (right). Both labels are written into the training conversation (Figure~\ref{fig:training-trajectory}).}
    \label{fig:annotation-flow}
\end{figure}

\paragraph{QA samples.}
We observe the intervals of the evidence span at the high rate, starting no earlier than the interval after the query, and all other intervals at the low rate. If the span continues after the answer, the high rate continues until the span ends. Since the sensing action in interval $k{-}1$ selects the rate of interval $k$, all sensing labels in interval $k{-}1$ are \sensehi if interval $k$ is at the high rate, and \senselo otherwise (see Appendix~\ref{app:supervision} for samples without a span start and for long samples).
For discourse, one step in the interval of the answer emits \tstart followed by the ground-truth answer, and all other steps emit \tsilence. We draw this step at random among the frames that come after the query and not before the end of the span.
The model thus learns to raise the rate just before the evidence starts and to answer once the evidence is complete.
\paragraph{Narration samples.}
For narration, the annotated span usually covers the whole video, so it does not say which intervals need the high rate, nor when each part of the description is due. We recover both from the video itself.
We sample each video at the high rate and give the frames, one at a time and together with the query, to an annotator model, Qwen3.5-27B~\citep{qwen35}. For every frame, the annotator outputs a tag and a short description of what is relevant to the query (Figure~\ref{fig:annotation-flow}). The tag is \texttt{CHANGED} if the action, event, subject, or scene relevant to the query has changed since the previous frame, and \texttt{SAME} otherwise. Since the annotator sees the query, the tags mark changes relevant to the task rather than any motion in the video. We chose Qwen3.5-27B because it can reason about the query and is small enough to label the whole corpus.
An interval is at the high rate if it contains at least one \texttt{CHANGED} frame, and at the low rate otherwise. As for QA, the sensing labels in interval $k{-}1$ are \sensehi if interval $k$ is at the high rate, and \senselo otherwise.
Most intervals have no relevant change: only 16.6\% contain a \texttt{CHANGED} frame. The high rate is thus used only where it is needed. There, the model sees a frame and can respond every $1/3$\,s, while a fixed rate of 1 FPS may miss a short change or see it only after it has ended.
We report a check of these tags against a second annotator in Appendix~\ref{app:supervision}.

The descriptions give the discourse labels. We go through the frames in order and keep a stored description. For each frame, we compare its description with the stored one, using the cosine similarity of their sentence embeddings (all-MiniLM-L6-v2~\citep{wang2020minilm,reimers2019sentence-bert}). If the similarity is below $0.72$, the frame adds new information: it emits \tstart, and its description becomes the stored one. Otherwise, it emits \tsilence.
The first frame of a video always adds new information, so it would always emit \tstart. We move this first response to the last frame before the first \texttt{CHANGED} frame, or to the last frame of the video if there is no \texttt{CHANGED} frame. In this way, the model learns to first observe in silence and to describe the scene just before it changes, as in the QA case.
Finally, a language model rewrites the descriptions at all \tstart steps into short text relevant to the query, with one call per video. If the call fails, we keep the original descriptions.

\paragraph{Conversation format.}
Each sample becomes a conversation with one user turn and one assistant turn per step (Figure~\ref{fig:training-trajectory}). The user turn holds the time of the frame and a placeholder for its visual tokens (\texttt{<|frame|>}); the first user turn also holds the query. The assistant turn holds the sensing label, the discourse label, and, after \tstart, the response text.
The times in a conversation are exactly those of the frames selected by its sensing labels. When loading a sample, we read each time, take the frame at that time from the video, and encode it in place of the placeholder. In this way, the model is trained only on the frames it would observe if it followed the sensing labels.

\paragraph{Training corpus.}
We apply this pipeline to public video datasets with time annotations. The resulting corpus has about 290K conversations, of which about 250K are QA samples and about 37K are narration samples. We train on about 276K of them: we leave out conversations with more than 256 frames and conversations whose times fall after the end of the video.
We also build about 10K Yes/No QA samples from TACoS Multi-Level~\citep{rohrbach2014coherent} and NExT-GQA~\citep{xiao2024can} videos, which we use in an additional fine-tuning stage. They ask whether a step is being performed, or whether the frames observed so far are enough to answer a question. Unlike the rest of the corpus, their answer can be No, or change from No to Yes as the video goes on.
We describe the main data sources and the composition of the corpus in Appendix~\ref{app:corpus}.

\begin{figure}[t]
\centering
\begin{lstlisting}[basicstyle=\small\ttfamily,numbers=none,xleftmargin=0pt,breaklines=true,columns=fullflexible,keepspaces=true,frame=tb,framesep=3pt,escapeinside={(*@}{@*)}]
(*@\textbf{user:}@*) <0.0 seconds>(*@\ctok{viscolor}{<|frame|>}@*)
Deliver an on-the-fly description of the video, highlighting salient actions, interactions, and changes in context as soon as they appear.
(*@\textbf{assistant:}@*) (*@\ctok{sensecolor}{<|lo-fps|>}@*) (*@\ctok{disccolor}{<|sil|>}@*)

(*@\textbf{user:}@*) <1.0 seconds>(*@\ctok{viscolor}{<|frame|>}@*)
(*@\textbf{assistant:}@*) (*@\ctok{sensecolor}{<|hi-fps|>}@*) (*@\ctok{disccolor}{<|sil|>}@*)

(*@\textbf{user:}@*) <2.0 seconds>(*@\ctok{viscolor}{<|frame|>}@*)
(*@\textbf{assistant:}@*) (*@\ctok{sensecolor}{<|lo-fps|>}@*) (*@\ctok{disccolor}{<|sil|>}@*)
(*@\textbf{user:}@*) <2.3 seconds>(*@\ctok{viscolor}{<|frame|>}@*)
(*@\textbf{assistant:}@*) (*@\ctok{sensecolor}{<|lo-fps|>}@*) (*@\ctok{disccolor}{<|sil|>}@*)
(*@\textbf{user:}@*) <2.7 seconds>(*@\ctok{viscolor}{<|frame|>}@*)
(*@\textbf{assistant:}@*) (*@\ctok{sensecolor}{<|lo-fps|>}@*) (*@\ctok{disccolor}{<|res|>}@*) Girl steps on escalator.

(*@\textbf{user:}@*) <3.0 seconds>(*@\ctok{viscolor}{<|frame|>}@*)
\end{lstlisting}
\caption{\textbf{Training conversation for a narration sample.} Blank lines separate the intervals, and \texttt{\ctok{viscolor}{<|frame|>}} is the placeholder that the frame at that time replaces when the sample is loaded.}
\label{fig:training-trajectory}
\end{figure}

\subsection{Training and Inference}
\label{sec:training}

We fine-tune a pretrained vision-language model on the conversations of Section~\ref{sec:data-pipeline}. We add the control tokens to its vocabulary, freeze the vision encoder and the layers that map its features into the language model, and train all other weights, including the token embeddings. Appendix~\ref{app:training-inference-details} gives the models and the training settings.

\paragraph{Loss.}
The loss is a weighted next-token cross-entropy over the assistant turns. Let $y_i$ be the target token at position $i$, and $p_i$ the probability that the model gives to $y_i$, given all frames and tokens before it. We minimize
\begin{equation}
\mathcal{L} = -\frac{1}{|\mathcal{V}|}\sum_{i\in\mathcal{V}} w_i \log p_i,
\label{eq:loss}
\end{equation}
where $\mathcal{V}$ is the set of target positions and
\begin{equation}
w_i =
\begin{cases}
\alpha_{y_i}\,(1-p_i)^2 & y_i\in\mathcal{S},\\[2pt]
12 & y_i=\tstart,\\[2pt]
1 & \text{otherwise}.
\end{cases}
\label{eq:weights}
\end{equation}
We need these weights because the control labels are unbalanced. Most intervals are at the low rate, so most sensing targets are \senselo. The weight $\alpha_c$ balances the two sensing tokens within each sample: $\alpha_c = N/(2n_c)$, where $n_c$ is the number of sensing targets equal to $c$ and $N$ is the number of all sensing targets in the sample. If a sample has only one of the two tokens, its weight is $1$. The factor $(1-p_i)^2$ gives more weight to the sensing targets that the model still gets wrong.
We train every sensing token, not only the one at $t_k$. Only the token at $t_k$ changes which frames are observed, but training all of them gives more sensing targets, and asks the model at every step whether the next interval needs the high rate.
Likewise, \tstart is much rarer than \tsilence, since a response starts at only a few steps of a conversation. We give each \tstart a weight of $12$, chosen empirically, so that the model does not learn to stay silent. The weights of the \tsilence targets differ between our models, and we give them in Appendix~\ref{app:loss-settings}.

\paragraph{Inference.}
At inference, the model reads the stream in a closed loop. At each step, it receives the new frame and its time, and generates its assistant turn with greedy decoding: a sensing token, chosen between \senselo and \sensehi, then a discourse token and, after \tstart, the response text. The sensing token at the last step of each interval selects the frames of the next interval. So, unlike in training, the observed frames now come from the model's own decisions. Past frames and turns stay in the context, which we bound for long streams (Appendix~\ref{app:compute}).

\section{Related Work}

\paragraph{Streaming VLMs.}
Recent work has started to treat video as a continuous stream rather than as a pre-segmented offline clip.
VideoLLM-Online~\citep{chen2024videollmonline} studies this setting by letting the model process incoming frames incrementally and decide when to produce an answer.
StreamO~\citep{xia2025streamo} extends this idea to a broader multi-task setting by collecting and unifying streaming supervision from multiple video datasets.
ThinkStream~\citep{liu2026thinkstream} builds a more synthetic pipeline, generating dense captions, instructions, and time-grounded reasoning traces from large-scale video sources.
AURA~\citep{lu2026aura} processes one-second video chunks with silence and response turns, and uses a dual sliding window with prefix-cache reuse. It also uses a fixed frame rate: videos are resampled to 2 FPS to build the training data, and frames arrive at the same rate at inference.

All these works fix the frame rate in advance, and so make a single trade-off for the whole stream: a rate high enough to capture brief events grows the context and the KV cache on static content, while a lower rate misses the moments that matter. The information needed to resolve this trade-off, such as the user query, the current scene, and what the model expects next, is available to the model itself. We therefore make the frame rate a decision of the model rather than a fixed parameter of the pipeline, and train the model to choose both how densely to observe the next interval and whether to respond at the current frame.

\paragraph{Frame rate and adaptive observation.}
Frame-rate ablations~\citep{xia2025streamo,li2025f16} show that temporal density has strongly task-dependent effects, and keyframe-selection methods~\citep{tang2025aks,hu2025frameselection} show that task-relevant information is distributed non-uniformly over time. However, these methods are not built for streaming video: the FPS comparisons use a single globally fixed test rate, and the selectors run offline with access to the full video and the query before choosing frames. Neither setting is available to a causal agent, which must commit to a frame rate for the next interval before seeing it. StreamODA instead predicts the rate of each interval causally, from the query and the frames observed so far.

A related line of work aims to reduce visual cost after acquisition. VideoLLM-MoD~\citep{wu2024videollmmod} adaptively allocates computation across visual tokens, while VideoStreaming~\citep{qian2024videostreaming} maintains a bounded representation for long-video understanding.
Our sensing action is complementary and acts earlier: it decides which future frames are read at all, before their visual tokens enter the model.

\section{Experiments}

\begin{table*}[t]
\centering
\small
\setlength{\tabcolsep}{4pt}
\begin{tabular}{@{}l cccccc c ccc c c@{}}
\toprule
& \multicolumn{7}{c}{Real-Time Visual Perception}
& \multicolumn{4}{c}{Forward Active Responding} & \\
\cmidrule(lr){2-8}\cmidrule(lr){9-12}
Method & OCR & ACR & ATR & STU & FPD & OJR & RTP
& REC & SSR & CRR & FAR & Avg. \\
\midrule

StreamAgent$$
& 71.2 & 53.2 & 63.6 & 53.9 & 67.3 & 58.7 & 61.3
& 35.9 & 48.4 & 52.0 & 45.4 & 53.35 \\

StreamO-7B$$
& 77.2 & 66.1 & 76.7 & 45.5 & 66.3 & 72.8 & 67.4
& 30.8 & 57.6 & \textbf{82.5} & 57.0 & 62.20 \\

ViSpeak$$
& 75.2 & 58.7 & 71.6 & 51.1 & 74.3 & 66.9 & 66.3
& 33.8 & 68.5 & 60.4 & 54.3 & 60.30 \\

MiniCPM-o-4.5$$
& 73.2 & 65.1 & 75.0 & 59.0 & 69.3 & 62.5 & 67.3
& \textbf{43.0} & 66.0 & 58.8 & 55.9 & 61.60 \\

AURA-8B$$
& \textbf{89.9} & 79.8 & 80.2 & 70.2 & 77.2
& \textbf{81.5} & \textbf{79.8}
& 30.4 & \textbf{75.8} & 61.3 & 55.8 & 67.80 \\

Qwen3-VL-8B-Instruct$$
& 54.5 & 58.7 & 68.5 & \textbf{70.3} & 68.1 & 49.5 & 61.6
& 21.2 & 51.3 & 40.4 & 37.6 & 49.60 \\

\midrule
StreamODA-8B
& 87.25 & \textbf{82.57} & 78.45 & 67.98 & \textbf{79.21}
& 80.43 & 79.31
& 38.68 & 75.20 & 62.50 & \textbf{58.79}
& \textbf{69.05} \\
StreamODA-4B (Qwen3.5)
& 76.51 & 60.55 & \textbf{81.03} & 58.43 & 74.26 & 79.35 & 71.69
& 14.76 & 61.53 & 63.33 & 46.54 & 59.11 \\
StreamODA-2B (Qwen3.5)
& 72.48 & 59.63 & 75.00 & 52.25 & 74.26 & 76.63 & 68.38
& 20.06 & 26.87 & 71.67 & 39.53 & 53.95 \\
\bottomrule
\end{tabular}
\caption{\textbf{OVO-Bench results}~\citep{niu2025ovo}. RTP and FAR are the mean accuracies over the Real-Time Visual Perception and the Forward Active Responding tasks, and Avg.\ is the mean of the two. Best result in bold.}
\label{tab:ovobench}
\end{table*}

\begin{table*}[t]
\centering
\small
\setlength{\tabcolsep}{4pt}
\begin{tabular}{@{}l cccccccccc c@{}}
\toprule
Method & OP & CR & CS & ATP & EU & TR & PR & SU & ACP & CT & Avg. \\
\midrule

StreamAgent
& 79.6 & 78.3 & 79.3 & 75.9 & 74.7 & 76.9
& 82.9 & 66.3 & 73.7 & 55.4 & 74.3 \\

ViSpeak
& 79.8 & 71.1 & 81.4 & 78.8 & 74.5 & 70.1
& 63.9 & 64.2 & 71.4 & 28.0 & 70.4 \\

MiniCPM-o-4.5
& 80.9 & \textbf{88.3} & 82.0 & 85.0 & 78.9 & 85.4
& 78.7 & 67.1 & 75.6 & 56.0 & 78.2 \\

Qwen3-VL-8B-Instruct
& 80.1 & 76.6 & 81.1 & 81.1 & 77.0 & 73.2
& 80.6 & 63.4 & 68.8 & \textbf{57.0} & 74.1 \\

VideoLLM-Online-8B
& 39.1 & 40.1 & 34.5 & 31.1 & 46.0 & 32.4
& 31.5 & 34.2 & 42.5 & 27.9 & 36.0 \\

ThinkStream-3B
& 83.7 & 70.3 & 76.0 & 82.7 & 76.7 & 78.2
& 76.9 & 70.7 & 74.4 & 45.2 & 75.0 \\

AURA-8B
& \textbf{87.5} & 84.4 & \textbf{93.4}
& \textbf{89.5} & 83.2 & \textbf{87.9}
& \textbf{86.1} & \textbf{76.4} & 82.4 & 47.7
& \textbf{83.2} \\
\midrule
StreamODA-8B
& 82.7 & 81.3 & 89.9 & 84.6 & 80.5 & 82.6
& 82.4 & 73.6 & \textbf{85.2} & 53.2 & 80.8 \\
StreamODA-4B (Qwen3.5)
& 81.7 & 73.4 & 84.2 & 82.7 & \textbf{83.8} & 74.8
& 69.4 & 70.3 & 69.4 & 44.0 & 74.7 \\
StreamODA-2B (Qwen3.5)
& 78.2 & 63.3 & 86.8 & 80.7 & 80.1 & 73.2
& 75.9 & 67.5 & 69.7 & 18.6 & 71.4 \\
\bottomrule
\end{tabular}
\caption{\textbf{StreamingBench results} on the Real-Time Visual Understanding tasks~\citep{lin2026streamingbench}. Avg.\ is the official accuracy over all questions, so it differs from the mean of the ten task columns. We ran StreamODA ourselves. Best result in bold.}
\label{tab:streamingbench}
\end{table*}

\paragraph{Research questions.}
We ask four questions.
(i) How does StreamODA compare with streaming models on real-time perception and forward responding?
(ii) Does the learned sensing policy place the high rate better than a random policy with the same budget, and how does it compare with always using the high rate?
(iii) Does adaptive sensing reduce context length and inference time compared with a fixed rate?
(iv) Does the approach also work with smaller models?

\paragraph{Models.}
Our main model, StreamODA-8B, is fine-tuned from Qwen3-VL-8B-Instruct~\citep{qwen3technicalreport}. For (iv), we also fine-tune Qwen3.5-4B and Qwen3.5-2B~\citep{qwen35}, which gives StreamODA-4B and StreamODA-2B. These two models use the loss settings of Appendix~\ref{app:loss-settings}. Our code is available at \url{https://github.com/axelera-ai-hub/research.stream-oda}.

\paragraph{Benchmarks.}
We evaluate on two groups of OVO-Bench tasks: Real-Time Visual Perception (RTP: OCR, ACR, ATR, STU, FPD, and OJR) and Forward Active Responding (FAR: REC, SSR, and CRR)~\citep{niu2025ovo}. We also evaluate on the Real-Time Visual Understanding tasks of StreamingBench~\citep{lin2026streamingbench}. At each step, a model can use only the frames observed so far. Appendix~\ref{app:benchmarks} lists the tasks. We report the accuracy of each task and, for OVO-Bench, the mean over the RTP tasks, the mean over the FAR tasks, and the mean of the two.
We leave out the Backward Tracing tasks of OVO-Bench. They ask about content that has already passed, which our model may have observed only at the low rate. Answering them needs a memory of past frames, which we leave to future work.

\paragraph{Baselines.}
We compare with offline and streaming models whose task-level results are publicly available: StreamAgent~\citep{yang2025streamagent}, StreamO~\citep{xia2025streamo}, ViSpeak~\citep{fu2025vispeak}, MiniCPM-o-4.5~\citep{yao2024minicpmv}, AURA~\citep{lu2026aura}, VideoLLM-Online~\citep{chen2024videollmonline}, ThinkStream~\citep{liu2026thinkstream}, and the base model Qwen3-VL-8B-Instruct. VideoLLM-Online and ThinkStream do not report FAR results on OVO-Bench, so they appear only in Table~\ref{tab:streamingbench}. StreamO does not report the StreamingBench tasks of our table, so it appears only in Table~\ref{tab:ovobench}.

\paragraph{Efficiency.}
For Figure~\ref{fig:matched-efficiency}, we profile StreamODA-4B and AURA~\citep{lu2026aura} on the same 20 OVO-Bench episodes from the six RTP tasks. Both models run on the same H200 node. Each trace spans 35\,s, from 30\,s before the annotated question time to 5\,s after it. We record input context length and time per step using the StreamODA evaluator for the 4B model and the vLLM server~\citep{kwon2023vllm} for AURA.

\paragraph{Inference settings.}
All StreamODA models use greedy decoding and generate at most 64 tokens per step. The context holds at most the 60 most recent steps, under a token cap of 36K for StreamODA-8B and 22K for the smaller models. A step keeps its frames and its assistant turn together, so they leave the context together. When the step with the query leaves the context, we insert the query into the oldest step that is still there, so the model never loses the question (Appendix~\ref{app:compute}).

\subsection{Main Results}

\paragraph{OVO-Bench.}
StreamODA-8B has the best average in Table~\ref{tab:ovobench}. It is the best model on FAR and nearly matches AURA on RTP. Compared with its base model, Qwen3-VL-8B-Instruct, it gains about 20 points on both RTP and FAR, so the gain comes from our training and not from the base model.

\paragraph{StreamingBench.}
On StreamingBench (Table~\ref{tab:streamingbench}), StreamODA-8B is second only to AURA on average. It is better than AURA on action perception (ACP) and counting (CT), two tasks where seeing changes as they happen matters.

\begin{figure*}[t]
\centering
\begin{tabular}{@{}c@{\hspace{0.01\textwidth}}c@{}}
\includegraphics[width=0.49\textwidth]{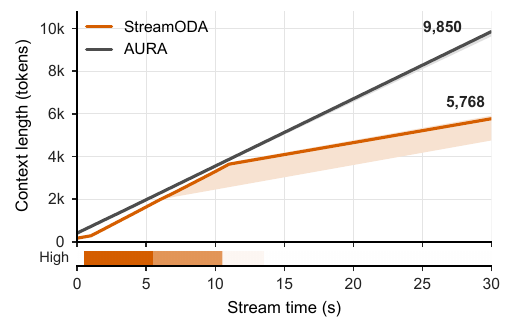} &
\includegraphics[width=0.49\textwidth]{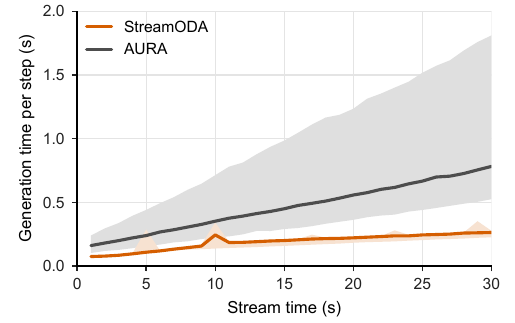} \\
\end{tabular}
\caption{\textbf{StreamODA-4B and AURA on the same 20 OVO-Bench episodes.} The traces start 30\,s before the annotated question time and end 5\,s after it. Both panels show the first 30\,s, ending at the question time. (left)~Input context length. The strip shows the fraction of episodes using the high frame rate at each second. (right)~Recorded time per step. Lines show medians across episodes and shading spans the 10th to 90th percentiles.}
\label{fig:matched-efficiency}
\end{figure*}

\begin{figure}[!t]
\centering
\includegraphics[width=\linewidth]{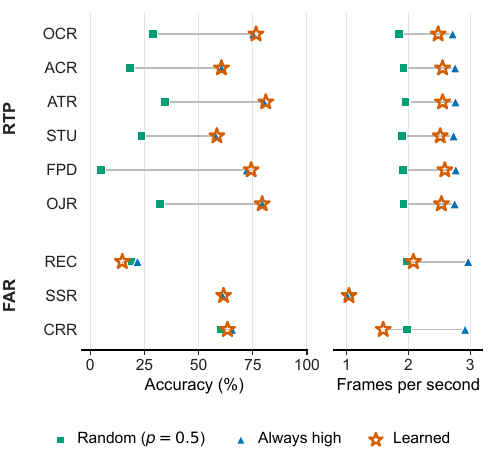}
\caption{\textbf{Sensing policies on OVO-Bench for StreamODA-4B.} Each row shows accuracy (left) and effective frame rate (right) for one task, under random ($p=0.5$), always-high, and learned sensing.}
\label{fig:pareto}
\end{figure}

\paragraph{Cost.}
Across the same OVO-Bench episodes, the median input context grows more slowly for StreamODA-4B than for AURA, reaching about 40\% fewer tokens after 30 seconds (Figure~\ref{fig:matched-efficiency}). The recorded time per step also grows more slowly for StreamODA-4B. Timings cover the model call for StreamODA and the full server request for AURA.

\subsection{Control and Sensing Ablations}

\paragraph{Setup.}
To measure the sensing policy alone, we keep StreamODA-8B and its own discourse decisions, and change only the sensing schedule. We compare five schedules: (a) always \senselo (1 FPS); (b) always \sensehi (3 FPS); (c) random, with the high rate chosen with probability $0.5$; (d) random, with the same share of high-rate intervals as the learned policy; and (e) the learned policy.
All schedules use the same bounded context: the query and the 60 most recent steps, with older steps removed as new frames arrive. Under this bound, the high rate also has a memory cost: at 3 FPS, the context covers a shorter stretch of the video, so older evidence is removed sooner. Table~\ref{tab:sensing-ablation-oracle} reports the sensing ablation for StreamODA-8B. Figure~\ref{fig:pareto} shows per-task accuracy and frame rate for StreamODA-4B.
\begin{table}[t!]
\centering
\small
\setlength{\tabcolsep}{4pt}
\begin{tabular}{@{}l cccc@{}}
\toprule
Sensing policy & High-rate & RTP & FAR & Avg. \\
\midrule
Always \senselo
    & 0\%    & 33.33 & 41.68 & 37.50 \\
Always \sensehi
    & 100\%  & 71.23 & 41.36 & 56.29 \\
Random ($p=0.5$)
    & 50\%   & 72.12 & 40.47 & 56.30 \\
Random (matched)
    & 16.6\% & 62.66 & 40.44 & 51.55 \\
Learned
    & 16.6\% & \textbf{79.25} & \textbf{58.82}
    & \textbf{69.03} \\
\midrule
Oracle controls
    & 22.2\% & 82.43 & 69.55 & 75.99 \\
\bottomrule
\end{tabular}
\caption{\textbf{Sensing ablation on OVO-Bench.} All policies use the same StreamODA-8B weights and a context bounded to the 60 most recent steps. High-rate is the share of high-rate intervals; Random (matched) uses the same share as the learned policy. The oracle uses ground-truth response times and privileged sensing, and is only a reference. The Learned row differs slightly from Table~\ref{tab:ovobench} because of the ablation protocol.}
\label{tab:sensing-ablation-oracle}
\end{table}

\paragraph{Results.}
At the same high-rate budget, the learned policy is far more accurate than random sensing (Table~\ref{tab:sensing-ablation-oracle}): where the model uses the high rate matters more than how often. For StreamODA-8B, the learned policy also achieves higher average accuracy than always-high sensing, while using about 70\% fewer input tokens and about 40\% less model time. Part of this gain comes from the bounded context: with fewer frames, the 60 retained steps cover a longer stretch of the video.

\paragraph{Oracle.}
To estimate how much is left to gain, we also replace the decisions of the model with privileged ones: \tstart at the ground-truth response times, and the high rate over the annotated evidence span for FAR, or over the 5\,s before the query for RTP, which has no evidence span. For RTP, the oracle also keeps the full context. This oracle cannot be used at inference, and we report it only as a reference. It improves over the learned policy mostly on FAR, and most of all on repetition counting (REC) and sequential steps (SSR), where a missed frame cannot be recovered later. Response timing and sensing are thus where the current model can improve most.

\paragraph{Smaller models.}
The last two rows of Table~\ref{tab:ovobench} give StreamODA-4B and StreamODA-2B. Both are better than Qwen3-VL-8B-Instruct on average, and the 4B model is better than the 2B model on both RTP and FAR. The 4B model is also better than the 2B model on StreamingBench (Table~\ref{tab:streamingbench}). Both are below StreamODA-8B, mostly on FAR. Their sensing is also less selective: on RTP, they use the high rate at almost every step. For both, setting the high rate while the model still writes its own sensing token gives a slightly higher average than the learned policy. With the learned policy, StreamODA-4B matches or slightly exceeds the accuracy of always-high sensing on all six RTP tasks, at a lower frame rate, and is more accurate than random sensing (Figure~\ref{fig:pareto}). It is also more accurate on RTP than a random policy that uses the high rate equally often, and answers more RTP questions in time. On FAR, the three policies are close: always-high sensing has a small lead, but the learned policy processes far fewer frames.

\section{Conclusion}

We introduced StreamODA, a streaming vision-language model that jointly learns when to increase its sensing rate and when to respond. On OVO-Bench, StreamODA-8B nearly matches AURA on real-time perception and outperforms it on forward responding. On StreamingBench, it scores higher than AURA on action perception and counting. Figure~\ref{fig:matched-efficiency} also shows that the input context of StreamODA-4B grows more slowly than that of AURA over the same video episodes. These results show that efficiency depends not only on how many frames are processed, but also on when they are observed. Our model chooses only between 1 and 3\,FPS, so it is only a first step toward more flexible sensing policies.

Future models could select from a much wider range, for example from 1 to 24\,FPS, based on the task and the current state of the stream. Importantly, adapting the frame rate also adapts the frequency of model decision points. This is critical in interactive settings such as robotics, where an agent may need to react within a fraction of a second during time-sensitive events, while much slower decisions are sufficient during less dynamic periods. We hope our work will foster research toward streaming agents that jointly adapt visual sensing, computation, and response timing to the demands of their environment.

\paragraph{Limitations.}
We do not evaluate the Backward Tracing tasks of OVO-Bench, since a model that observed past content only at the low rate needs a memory of past frames to answer them. The smaller StreamODA models use the high rate at almost every RTP step, so their sensing saves less than that of StreamODA-8B. Finally, the cost comparison with AURA uses 20 episodes, and the two models are timed with different serving code.

\clearpage
\newpage

\section{Acknowledgments}

This work is supported by the European Union through the European High Performance Computing Joint Undertaking (EuroHPC JU) under Grant 101202459 (DARE-SGA1).

\bibliography{references}

\clearpage
\newpage
\appendix

\section*{Appendix}

This appendix gives the training configuration, the loss settings, the compute and inference settings, the corpus composition, the supervision pipeline, the annotation prompts, and the benchmark tasks.

\section{Training Details}
\label{app:training-inference-details}

\subsection{Training configuration}
We fine-tune all weights of the language model of Qwen3-VL-8B-Instruct, including the token embeddings, and freeze the vision encoder, the visual merger, and the deep-stack mergers. We use no LoRA or other adapters. Table~\ref{tab:app-training} gives the settings of StreamODA-8B.

\begin{table}[t]
\centering
\small
\setlength{\tabcolsep}{4pt}
\begin{tabularx}{\columnwidth}{@{}lX@{}}
\toprule
Field & Value \\
\midrule
Base model & \texttt{Qwen/Qwen3-VL-8B-Instruct} \\
Training mode & Full LM and embeddings; visual modules frozen \\
Training examples & 276,278 \\
Optimizer & Fused AdamW, $\beta_1{=}0.9$, $\beta_2{=}0.95$, $\epsilon{=}10^{-8}$ \\
Learning rate & $10^{-5}$ peak; cosine decay; 3\% warmup \\
Regularization & Weight decay 0.1; gradient clipping 1.0 \\
Batch size & 1 per GPU; 4 GPUs; 16 accumulation steps; global batch 64 \\
Training duration & 1 epoch; 4,317 optimizer steps \\
Maximum length & 36,000 tokens; overlength samples discarded; no packing \\
Visual input &3,136--100,352 pixels per frame \\
Precision & BF16; loss logits evaluated in FP32 \\
Distributed training & DeepSpeed ZeRO-3 with gradient checkpointing \\
Software & MS-Swift \texttt{3.10.0.dev0}; Transformers \texttt{5.8.1} \\
Seed & 42 \\
\bottomrule
\end{tabularx}
\caption{Training configuration of StreamODA-8B.}
\label{tab:app-training}
\end{table}

\subsection{Loss settings per model}
\label{app:loss-settings}
The weights of the \tsilence targets in Eq.~\eqref{eq:weights} differ between our models.
For Qwen3-VL-8B, the \tsilence targets of a sample share a total weight of $1$, so that long silent stretches do not dominate the loss. This model also uses an extra term that pushes \tstart above \tsilence at the positions $\mathcal{J}$ where a response starts:
\[
\frac{\lambda}{|\mathcal{J}|}\sum_{j\in\mathcal{J}}\operatorname{softplus}\!\left(z_{\tsilence,j}-z_{\tstart,j}+m\right),
\]
where $z_{c,j}$ is the logit of token $c$ at position $j$, $\lambda=1$, and $m=2$. The term is zero when a sample has no response start.
For the Qwen3.5 models, each \tsilence target has weight $1$, and there is no extra term. In addition, a \tsilence that comes before a \tstart in the same interval is left out of the loss. For QA samples, the step of a response within its interval is drawn at random (Section~\ref{sec:data-pipeline}), so a silence at an earlier step of that interval is not a mistake to avoid.

\section{Compute and Inference Configuration}
\label{app:compute}

\subsection{Compute infrastructure}

We train StreamODA-8B on one node with four NVIDIA H200 GPUs, in BF16 with DeepSpeed ZeRO-3. One epoch takes 4,317 optimizer steps and about 119 hours. We also run the OVO-Bench evaluation and the efficiency comparison with AURA on H200 GPUs.

\subsection{Online inference and bounded context}

Inference uses greedy decoding ($T=0$) and at most 64 generated tokens per step. Neither training nor inference uses a system message.

At each observed frame, the model emits a sensing token followed by a discourse token and, when the discourse action is \tstart, response text. Let $X_i=(U_i,A_i)$ denote step $i$, where $U_i$ is the user turn with the frame and its time, and $A_i$ is the full assistant turn. After $n$ steps, the full history is $\mathcal H_n=[X_1,\ldots,X_n]$.

Let $Q$ denote the original task query. For any candidate suffix $\mathcal W$, define the query-preserving transformation
\begin{equation}
\mathcal R_Q(\mathcal W)=
\begin{cases}
\mathcal W, & Q\in\mathcal W,\\
\operatorname{InsertFirst}(Q,\mathcal W), & Q\notin\mathcal W,
\end{cases}
\label{eq:query-reinsertion}
\end{equation}
where $\operatorname{InsertFirst}(Q,\mathcal W)$ inserts the query text into the first retained user turn, without adding a system message or an extra visual turn. While the original query turn is retained, the query stays at its original position, and its time changes only through the shift applied to all retained times (Eq.~\eqref{eq:timestamp-rebasing}). Once the query turn is removed, the query is inserted into the first retained user turn. Since this turn defines the new time origin, the inserted query appears at time $0$.

The inference context is bounded by at most $B=60$ steps and a token budget $L$, with $L=36{,}000$ for StreamODA-8B and $L=22{,}000$ for the Qwen3.5 models. The number of retained steps is
\begin{equation}
b_n=
\max\left\{
b\leq\min(B,n):
\operatorname{Tok}\!\left(
\mathcal R_Q\!\left(
\operatorname{Tail}_b(\mathcal H_n)
\right)\right)
\leq L
\right\},
\label{eq:retained-turn-count}
\end{equation}
where $\operatorname{Tok}(\cdot)$ is the multimodal token count after applying the chat template and visual preprocessing. The context at step $n$ is
\begin{equation}
\mathcal C_n=
\mathcal R_Q\!\left(
\operatorname{Tail}_{b_n}(\mathcal H_n)
\right).
\label{eq:bounded-context}
\end{equation}
A user turn and its assistant turn are kept or removed together, so the control tokens and response text that the model generated stay available as long as their step is in the window.

Times are shifted so that the first retained step starts at $0$. Let $\tau_i$ be the time of step $i$, and $j_n=n-b_n+1$ the index of the first retained step. Each retained time is shown as
\begin{equation}
\widetilde \tau_i=\tau_i-\tau_{j_n},
\qquad j_n\leq i\leq n.
\label{eq:timestamp-rebasing}
\end{equation}
This changes only the time origin and keeps the time between any two steps.

\section{Dataset and Supervision Pipeline}
\label{app:data-details}

\subsection{Corpus composition}
\label{app:corpus}

We build our training corpus from public video datasets with time annotations. Question answering and event grounding mainly use LLaVA-Video-178K~\citep{zhang2024videoinstructiontuningsynthetic}, QVHighlights~\citep{lei2021qvhighlights}, Koala-36M~\citep{wang2025koala36m}, ActivityNet and its QA and captioning derivatives~\citep{caba2015activitynet,krishna2017dense,yu2019activityqa}, ReXTime~\citep{chen2024rextime}, NExT-QA and NExT-GQA~\citep{xiao2021next,xiao2024can}, grounded QA over Ego4D narrations~\citep{grauman2022ego4d,di2024groundvqa}, and HowToCaption over HowTo100M~\citep{shvetsova2024howtocaption,miech2019howto100m}. Sources for narration and captioning include TACoS~\citep{rohrbach2014coherent}, HiREST~\citep{Zala2023HiREST}, and YouCook2~\citep{zhou2018towards}, complemented by locally generated weak supervision.

The training corpus contains 287,129 streaming conversations. We train on 276,278 of them: we leave out 4,157 conversations with more than 256 frames and 6,694 conversations whose times fall after the end of the decoded video. Table~\ref{tab:app-corpus-tasks} gives its task composition. The 9,834 Yes/No samples of the additional fine-tuning stage are not included in these counts.

\begin{table}[t]
\centering
\small
\begin{tabular}{@{}lr@{}}
\toprule
Task family & Conversations \\
\midrule
Question answering & 250,279 \\
Event grounding & 18,576 \\
Narration & 8,607 \\
Action captioning & 5,620 \\
Event captioning & 4,047 \\
\midrule
Total & 287,129 \\
\bottomrule
\end{tabular}
\caption{\textbf{Composition of the training corpus.} Counts are before leaving out the conversations that are too long or whose times fall after the end of the video. Event grounding and the three tasks below it are the narration samples.}
\label{tab:app-corpus-tasks}
\end{table}

The main sources are LLaVA-Video (136,706 conversations), QVHighlights (28,430), Koala (25,772), ActivityNet (14,998), and HowToCaption (14,607). The remaining 66,616 conversations draw on additional sources, including Ego-TimeQA, ReXTime, NExT-QA/GQA, TACoS, HiREST, and YouCook2, as well as locally generated weak supervision. Depending on the source, the conversion uses question-answer pairs, evidence spans, segment captions, step boundaries, or query-conditioned saliency labels.

\subsection{Causal supervision construction}
\label{app:supervision}

For narration samples, we first sample each video at 3 FPS and tag each frame as \texttt{SAME} or \texttt{CHANGED} with respect to the query. A one-second interval receives \sensehi if any of its three frames is \texttt{CHANGED}, and \senselo otherwise. For QA data, the high-rate intervals follow the evidence span, as described in Section~\ref{sec:data-pipeline}. Sensing labels are shifted back by one interval, so that an action in interval $k-1$ opens the frames of interval $k$.

For QA samples without an annotated span start, we estimate the start with TimeLens2~\citep{zhu2026timelens2}, a video temporal grounding model. When this fails, the high rate covers at most the five seconds before the answer, starting no earlier than the previous answer or the query. Samples that would exceed 256 frames or the training limit of 22{,}000 tokens get their high-rate part shortened, one interval at a time from the start, until they fit.

To check the narration tags, we compared them with those of a second annotator, GPT-6 Astra, on 1{,}000 frames from 11 videos. The two agree on 92\% of the frames (Cohen's $\kappa=0.48$) and find a similar number of changes (78 and 90), but agree on only about half of them ($F_1=0.52$ on \texttt{CHANGED} frames). This measures agreement between two models, not accuracy against human labels.

\subsection{Frame annotation prompts}

Figure~\ref{fig:annotation-prompts} shows the prompts of the annotation stage.
\begin{figure}[!t]
\centering

\promptpanel{(a) Query-aware frame comparison}{6.2cm}{%
You are comparing two consecutive video frames.\\
Task: ``\{task\_query\}''\\
Segment context (for reference -- describe what you actually see,
even if it differs): ``\{coarse\_label\}''\\[2pt]

The first image is the previous frame
(\(t=\{\text{prev\_timestamp}\}\,\mathrm{s}\)).\\
The second image is the current frame
(\(t=\{\text{curr\_timestamp}\}\,\mathrm{s}\)).\\[2pt]

Previous description: ``\{prev\_description\}''\\[2pt]

Use only facts that are directly visible in the two frames.\\
Do not infer intent, cause, identity, future actions, emotions,
or off-screen events.\\[2pt]

Compare the two frames. Then:\\[1pt]

1. Tag the change:\\
\quad-- SAME: the same action/event/scene is still ongoing, with
only minor visible progression\\
\quad-- CHANGED: the action, event, subject, or scene has materially
changed\\[1pt]

2. Describe the current frame in 8--12 words, focusing on what is
relevant to the task. Keep the description factual and standalone.\\[2pt]

Output format (exactly these two lines):\\
change: SAME or CHANGED\\
description: \(<\)standalone caption of the current frame\(>\)
}

\vspace{5pt}

\promptpanel{(b) Task-aware rewrite pass}{4.1cm}{%
You are writing streaming commentary for a video analysis task.\\[2pt]

Task: ``\{task\_query\}''\\
Segment answer: ``\{coarse\_label\}''\\
Task type: \{task\_type\}\\[2pt]

Frame-by-frame observations (from VLM):\\
\{frame\_descriptions\}\\[2pt]

Rewrite the text at each marked position to be concise and relevant
to the task.\\
\quad-- Start: standalone sentence, 8--15 words, describing what is
happening relative to the task\\[2pt]

\{positions\}\\[2pt]

Output exactly \{n\_positions\} lines, one per position:\\
1: \(<\)rewritten text\(>\)\\
2: \(<\)rewritten text\(>\)\\
\ldots
}

\caption{Annotation prompts. The first pass tags each frame as \texttt{SAME} or \texttt{CHANGED} with respect to the query and describes it. The second pass rewrites the descriptions at the \tstart steps into short text relevant to the task. Fields in braces are filled in by the pipeline.}
\label{fig:annotation-prompts}
\end{figure}

The annotation stage uses Qwen3.5-27B served in BF16 with temperature 0.6, at most 128 output tokens, and thinking disabled. Input frames are resized to a maximum side of 768 pixels.

\subsection{Benchmark tasks}
\label{app:benchmarks}
On OVO-Bench, the RTP tasks are Optical Character Recognition (OCR), Action Recognition (ACR), Attribute Recognition (ATR), Spatial Understanding (STU), Future Prediction (FPD), and Object Recognition (OJR). The FAR tasks are Repetition Event Count (REC), Sequential Steps Recognition (SSR), and Clues Reveal Responding (CRR).
On StreamingBench, the ten Real-Time Visual Understanding tasks are Object Perception (OP), Causal Reasoning (CR), Clips Summarization (CS), Attribute Perception (ATP), Event Understanding (EU), Text-Rich Understanding (TR), Prospective Reasoning (PR), Spatial Understanding (SU), Action Perception (ACP), and Counting (CT).

\end{document}